# An Audited LLM Framework and Synthetic Text Dataset for Structuring Rectal Cancer MRI Narratives

Maria Batrakova, MSc[1], Ana Miguel Simões, MD[2], João Abrantes, MD[2], Pedro Gouveia, MD PhD[1,3], João Santinha, PhD[1,3]

*1 Digital Surgery LAB, Champalimaud Foundation, Lisbon, Portugal*

*2 Department of Radiology, Unidade Local de Saúde de Trás-os-Montes e Alto Douro, Vila Real, Portugal*

*3 Faculty of Medicine, University of Lisbon, Lisbon, Portugal*

Corresponding author: Maria Batrakova, MSc, Digital Surgery LAB, Champalimaud Foundation, Avenida Brasília, 1400-038 Lisboa, Portugal.

Email: maria.batrakova@research.fchampalimaud.org.

## ABSTRACT

**Objective:** To develop an auditable framework and paired synthetic dataset for evaluating the conversion of rectal cancer MRI staging narratives into structured reports.

**Materials and Methods:** A template based on European Society of Gastrointestinal and Abdominal Radiology recommendations, reviewed by a senior radiology resident, guided rule-based generation of structured records, of which 1,000 were selected by stratified sampling. To simulate reporting variation, the records incorporate conditional missing values, implicit nulls and unit conversions from cm to mm. Narratives were generated with GPT-4.1 and audited with DeepSeek-R1-0528, which rewrote those with major mismatches (n=14). Human review covered the generation rules and 20 structured-narrative pairs. Six model configurations (one proprietary, five open-weight) were scored on extracting the structured fields from a pre-release version of the corpus.

**Results:** The released CSV file pairs 1,000 narratives with 25 structured target fields; code and metadata are open. Mean F1 ranged from 0.68 to 0.91 across the 24 categorical and numeric fields and from 0.70 to 0.91 across the mandatory subset, and cosine similarity for the single free-text field from 0.85 to 0.92; Phi-4, BioMistral-7B-DARE and Llama-3.3-70B-Instruct performed within 0.03 F1 of the proprietary baseline.

**Discussion:** The corpus targets post-interpretation structuring of the radiologist’s documented narrative and contains text only. Agreement with generated labels does not establish accuracy on real clinical narratives.

**Conclusion:** The framework and corpus provide an openly available synthetic resource for stress-testing narrative-to-schema extraction, pending validation on real reports.

## BACKGROUND AND SIGNIFICANCE

Structured radiology reports improve completeness and consistency and support analytics, quality assurance and machine-readable data exchange.[1-3] For rectal cancer, the 2016 European Society of Gastrointestinal and Abdominal Radiology (ESGAR) consensus defines the magnetic resonance imaging (MRI) primary-staging elements that guide treatment.[4] Despite these benefits, many reports remain free text because radiologists may perceive templates as burdensome and distracting.[5, 6] Large language models (LLMs) could convert narrative reports into structured records, but evaluating such systems requires paired structured and free-text reports,[7-11] which are expensive to curate and difficult to share.[12]

Alternatively, vision-language models (VLMs) generate reports directly from images, an upstream task that requires interpreting the scan.[13, 14] Even in chest radiography, the most studied modality, hallucination rates ranged from 0.3% to 17.4% across five VLMs.[15] For computed tomography and MRI, early models, including one evaluated on rectal MRI, remain at the research stage,[14, 16] and a systematic review found insufficient evidence of autonomous clinical readiness.[17]

In rectal cancer MRI, by contrast, extraction from real reports achieved high accuracy, although performance decreased when the model also reasoned about staging.[18] Therefore, a privacy-preserving benchmark is needed for such tasks. A synthetic corpus can meet this need: it pairs each narrative with known field-level references without exposing patient reports and enables open benchmarking and fine-tuning.[19-21]

The extraction task to be benchmarked starts after image interpretation: radiologists report as usual, and an LLM maps the narrative onto a predefined schema for their review. Undocumented fields stay empty, so omissions can be completed before sign-off.

Such a benchmark can be built by exploiting an asymmetry described by Josifoski et al.: producing a narrative from a structured record is easier for LLMs than recovering the record from the narrative.[22] Narrativising rule-based structured records therefore yields reference-labelled pairs, provided the records follow explicit constraints and the generated text is audited.

## OBJECTIVE

We aimed to develop and openly release an auditable synthetic benchmark for schema-constrained extraction from rectal cancer MRI narratives. Expert-reviewed probabilistic rules generate structured references; diversification introduces missing values, nulls and mixed units; GPT-4.1 (gpt-4.1-2025-04-14)[23] generates narratives; and DeepSeek-R1-0528[24] audits alignment and rewrites major mismatches. The corpus may also support domain-adapted fine-tuning, which was not evaluated; no patient data are released.

# MATERIALS AND METHODS

## Template and schema

The structured template follows the 2016 ESGAR recommendations[4] and was refined in consultation with a senior radiology resident with abdominal imaging expertise (A.M.S.) to align with local reporting practice. The generation template comprises 27 fields grouped into four clinically relevant domains: local tumour status, mesorectal fascia (MRF) involvement, lymph nodes and tumour deposits, and extramural vascular invasion (EMVI). The full data dictionary, including field definitions, data types, allowed values, and nullable fields, is provided in Supplementary Table S1. All 27 fields were used during narrativisation. Of these, 25 are released as extraction targets; extramesorectal_location and shortest_distance_to_MRF_mm served as auxiliary generation variables and are excluded from the released extraction-target set. We used the mandatory and nonmandatory field designations in our local adaptation of the primary-staging template proposed by the 2016 ESGAR consensus panel.[4] A mandatory subset comprises 20 of the 24 categorical and numeric fields evaluated using F1, excluding the four lymph-node size and morphology sub-counts (Supplementary Table S1, fields 18-21).

## Stage 1: rule-based structured report generation

A Python generator samples structured records under predefined anatomical constraints and probabilistic rules. The distal tumour border is sampled uniformly between 0.1 and 11.5 cm from the anorectal junction. Rectal level is assigned from the distal border plus a fixed offset of 3.5 cm (low up to 5 cm, mid up to 10 cm, high above 10 cm), and the relation to the anterior peritoneal reflection from the distal border alone (below under 6.0 cm, above from 6.9 cm, otherwise at the level of the reflection). Tumour length is sampled after T-stage from stage-specific normal distributions with a lower bound (mean 1.0 cm for T1-2, 3.0 cm for T3a-b, 3.5 cm for T3c-T4a and 4.0 cm for T4b; minimum 0.5 cm for T1-2 and 2.0 cm otherwise). Morphology is sampled as polypoid, semi-annular or annular with weights of 1, 1 and 0.15. Polypoid and semi-annular tumours receive start and end clock positions sampled between 1 and 12, from which involved quadrants are derived; annular tumours span the full circumference and have no start or end clock positions in the released records.

T-stage is assigned through conditional sampling. T4a is assigned, with the peritoneum or the peritoneal reflection as the invaded structure, when a narrow tumour occupies the anterior wall: at or above the reflection, exactly three of the clock positions from 9 to 3 within a span of at most four positions; below the reflection with a distal border more than 5 cm from the anorectal junction, exactly two of the positions from 10 to 2 within a span of at most three. For other tumours whose distal border lies within 1.5 cm of the anorectal junction, T-stage is sampled with weights that favour advanced stages (0.3 for T1-2, 1 for T3a, 2 for T3b and T3c, 3 for T3d and 4 for T4b), and sphincter-complex involvement and its lowest extent are sampled conditional on stage: none or internal sphincter only for T1-2; none or internal sphincter with intersphincteric plane for T3; and, for T4b, either involvement of the external sphincter or invasion of another structure. All remaining tumours are sampled with weights of 0.5 for T1-2 and 1 for each of T3a to T3d and T4b, without sphincter involvement. T4b invasion targets are selected from anatomical lookup tables indexed by involved quadrant and relation to the reflection. These rules are modelling assumptions rather than empirically validated relationships.

Mesorectal fascia involvement, suspicious lymph-node counts and categories, tumour deposits, and EMVI are generated using stage-dependent probabilities and anatomical consistency rules. Nodal stage is derived from regional node counts and deposit presence. EMVI is sampled according to T-stage and is required when recorded as the cause of fascia involvement. A pool of 100,000 records is generated, from which 1,000 are sampled without replacement within joint T-stage–location strata. Target T-stage weights are 10:5:10:5:10:20:30 for T1-2, T3a, T3b, T3c, T3d, T4a and T4b (11%, 6%, 11%, 6%, 11%, 22% and 33% of the sample), crossed with 40% low-, 20% mid-, and 40% high-rectal tumours; strata with too few eligible records in the pool, including low-rectal T4a, which the rules do not generate, are filled at random from the remaining pool. These quotas ensure coverage across stage and location categories and deliberately enrich advanced-stage cases rather than reproduce clinical prevalence. The selected subset contains 318 low-, 247 mid-, and 435 high-rectal tumours. After the post-review corrections (see Audit and expert review) and Stage 2 masking, the released records comprise 127 T4a and 331 T4b tumours (45.8% T4) and 521 EMVI-positive records (52.1%); EMVI prevalence is an outcome of generation, correction and selection, not an explicit sampling target (Figure 1).

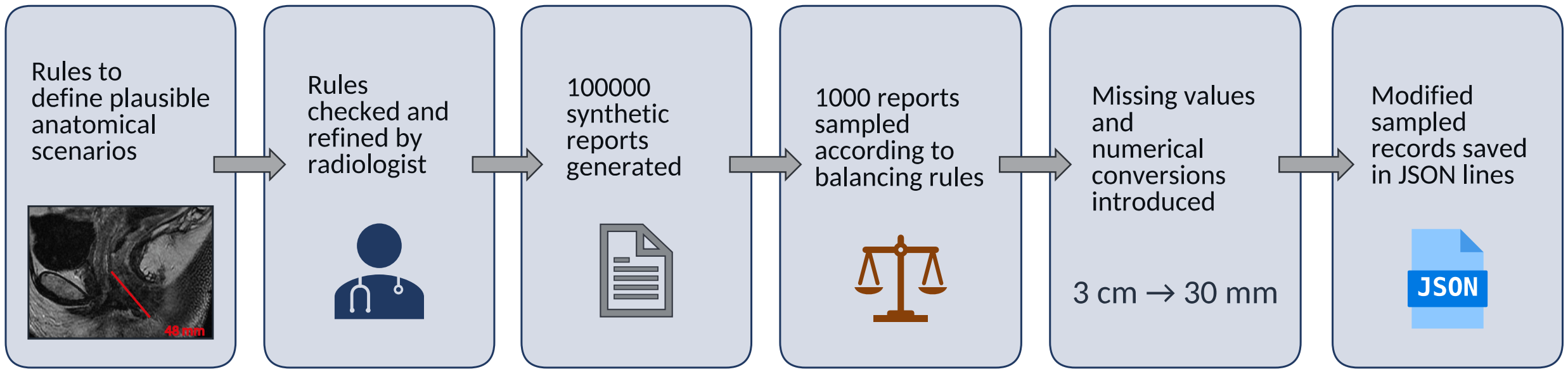

**Figure 1.** Rule-based pipeline for generating synthetic structured reports.
MRI inset adapted from Santiago I, et al. Insights Imaging 2020;11:100 (CC BY 4.0).

## Stage 2: diversification of the structured reports

Before narrativisation, the 1,000 balanced records are perturbed to simulate reporting variation. Missingness is introduced with conditional, cascading logic. For example, the anal sphincter complex invasion field is masked in 3% of low-rectum records; mesorectal fascia involvement is masked in 3% of applicable records, with its dependent fields changed: shortest distance to MRF and its circumferential location to null, and cause of involvement to missing. These examples illustrate the masking procedure; the field-level missingness distributions are reported in Supplementary Table S2. Lymph-node and tumour-deposit counts equal to zero are rewritten as null to mimic reports that omit absent findings rather than explicitly stating zero. Finally, the distance from the anorectal junction and the tumour length are each converted from cm to mm with 40% probability in the records supplied for narrativisation, renaming the corresponding JavaScript Object Notation (JSON) key and scaling the value by 10. The structured ground truth retains these measurements in centimetres.

The masking rates (1–5% per field) and the 40% conversion probability are stress-test parameters rather than estimates from clinical data; users can change them by re-running the Stage-2 notebook with their own rates.

### Stage 3: GPT-4.1 narrativisation

Each diversified structured record is passed to GPT-4.1 using the fixed model snapshot gpt-4.1-2025-04-14[23] (temperature = 0.3, top_p = 0.95, max_tokens = 550) through the application programming interface (API). The prompt includes radiological context summarised using ChatGPT (web interface) from open reference resources (Radiopaedia, Radiological Society of North America, and Radiology Assistant), reproduced in full in Supplementary Text S1. Five anonymised rectal cancer MRI reports, translated from Portuguese into English, were supplied separately as few-shot style exemplars (Figure 2). The prompt instructs the model to omit null or missing values and, by design, MRF status for T1–T2 tumours and sphincter status beyond 1 cm from the anorectal junction. The structured record and narrative are stored together as a paired row.

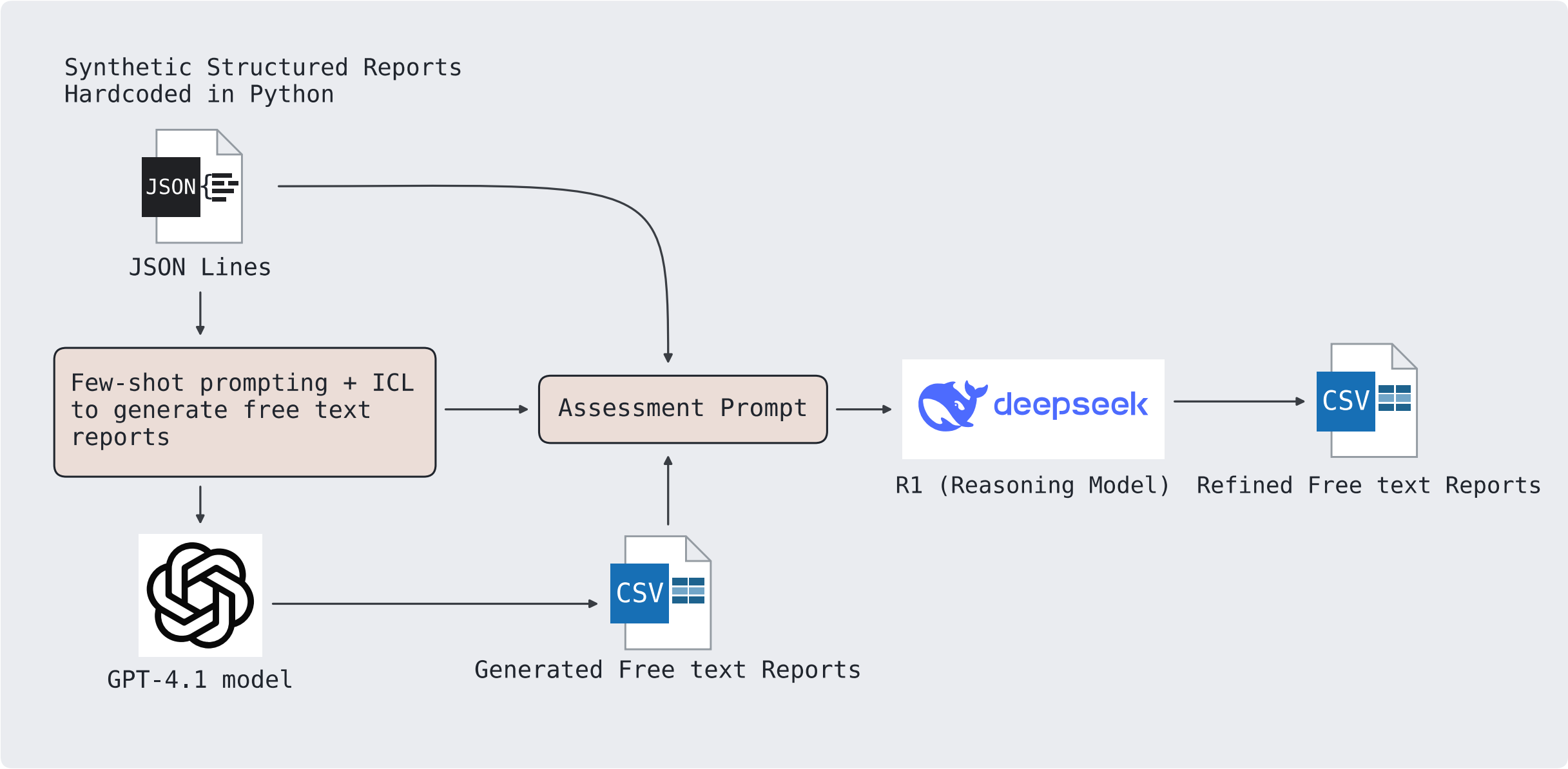

**Figure 2.** Structured-to-free-text synthetic report generation and refinement workflow.

### Stage 4: DeepSeek-R1-0528 audit and correction

Each structured-report–narrative pair is submitted to DeepSeek-R1-0528[24] through the API using the model identifier deepseek-reasoner. The assessment prompt incorporates the complete generation prompt, including the radiological context and five anonymised report exemplars translated into English, and requests one of three labels: Perfect, Minor issues, or Major issues. Pairs labelled Major issues undergo a separate correction call containing the structured report, original narrative, and the same five report exemplars as stylistic guidance. The correction prompt instructs the model to rewrite the narrative to faithfully reflect the structured findings; no assessment rationale is passed between calls because the assessment returns only a categorical label. Both assessment and correction use provider-default settings, with no explicit temperature, top_p, or maximum-token limit supplied in the requests. The audit label and corrected narrative are stored alongside the original pair during pipeline development; the released Zenodo dataset contains the final structured record and its corresponding narrative.

## Human review and extraction benchmarking

Validation examined clinical plausibility through expert review, structured-narrative alignment through expert and automated review, and information preservation through extraction benchmarking. A.M.S. reviewed the generator’s anatomical and staging rules, prompting revisions before final synthesis, then assessed 20 pairs selected to cover varied scenarios. A structured form rated alignment, narrative quality and plausibility and invited comments. This review preceded final narrativisation: narratives were regenerated from the corrected structured records using the final prompt, assuming that prompt adherence would preserve alignment, and then audited by DeepSeek-R1-0528. The audit checks agreement with structured references and rewrites major mismatches; it does not independently validate those references.

The extraction benchmark was run during development, in 2025, on a pre-release version of the corpus: 1,000 records generated before the post-review rule corrections, then narrativised and audited with an earlier version of the pipeline. Six model configurations extracted the structured fields from each of its narratives (Figure 3): a proprietary baseline, Gemini 2.0 Flash,[25] and five open-weight models, Llama-3.2-3B-Instruct,[26] Llama-3.1-8B-Instruct,[27] Llama-3.3-70B-Instruct (4-bit),[28] Phi-4 (8-bit),[29] and BioMistral-7B-DARE (8-bit).[30] Supplementary Table S3 lists the identifier, release date, knowledge cutoff, access route, quantisation and decoding settings of the eight models used for generation, audit and extraction. Both zero-shot and few-shot prompting were tested; few-shot results are reported: all six were prompted with synthetic example pairs not among the evaluated narratives, using the same extraction instructions and the JSON schema of the target Pydantic template (RectalCancerReport). For the open-weight models, the instructions were given as the system message and the narrative as the user message. The instructions required measurements in centimetres, converting from millimetres where necessary, and null for findings that were not reported. For the open-weight models, the template was enforced by schema-constrained decoding with the greedy sampler of Outlines[31] (0.x series), using Hugging Face Transformers and, for the quantised configurations, bitsandbytes; exact library versions were not recorded. Inference ran on premises on an NVIDIA RTX A6000 graphics processing unit (48 GB of VRAM) in a Docker container. For Gemini 2.0 Flash, the template was enforced through the structured-output mode of the Gemini API: requests to gemini-2.0-flash were sent via the API with response_mime_type set to application/json and response_schema set to RectalCancerReport, and the returned JSON text was stored for scoring. No other generation parameters were specified, so provider defaults applied. Each of the 24 fields with categorical or numeric values was scored against the reference by exact match. Reference and extracted values were compared as strings, so every distinct value of a field was a class: the categorical options, including the explicit “missing” and “not applicable” values; each distinct numeric value; and null, which was treated as a class of its own. Numeric values were compared in the units of the schema (centimetres for the two length fields) without tolerance, so a value given in millimetres in the narrative had to be converted by the model. For each class, a record was a true positive when the extracted and reference values both equalled that class, a false positive when only the extracted value did, and a false negative when only the reference value did. Precision, recall and F1 were computed per class and macro-averaged (unweighted mean) across the classes of the field, with a metric set to 0 where its denominator was 0; the error rate of a field is the proportion of the 1,000 records in which the extracted value differed from the reference. Tables 1 and 2 report the unweighted means of these per-field values across fields. The remaining released field, structures with possible invasion, is a free text field and was evaluated separately by cosine similarity. For each record in which both the reference and the extracted value were non-empty, a term frequency-inverse document frequency (TF-IDF) vectoriser was fitted to the two strings and the cosine similarity of the resulting vectors was computed with scikit-learn[32] (TfidfVectorizer and cosine_similarity); records in which either value was empty were excluded, and similarities were averaged per model. Reporting follows the REFINE checklist (Supplementary Material).[33]

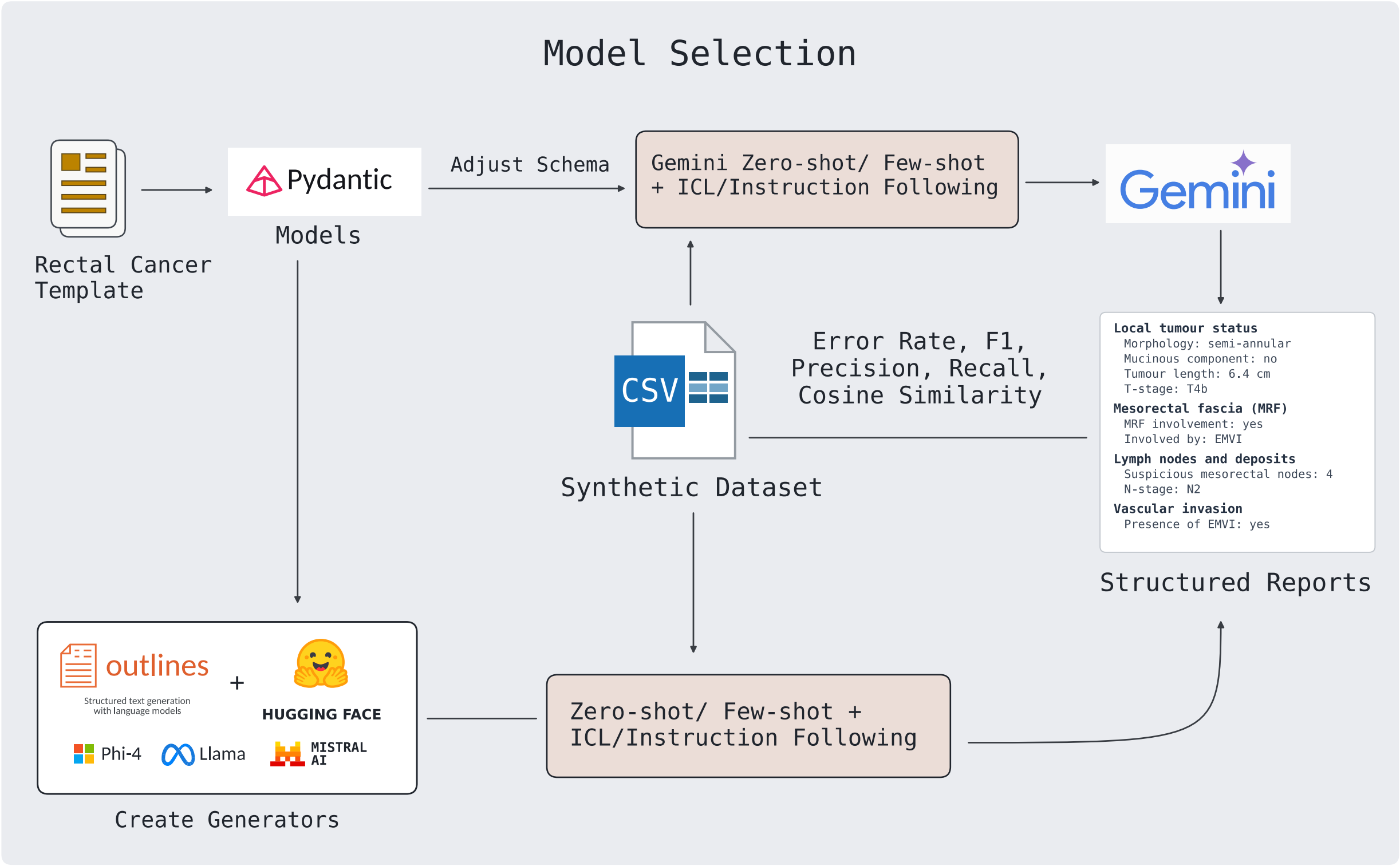

**Figure 3.** LLM benchmarking pipeline. Zero-shot and few-shot prompting were both tested; the reported results use few-shot prompting.

## Ethics statement

The released dataset is fully synthetic and contains no patient data. Five rectal cancer MRI reports from routine clinical practice at ULS Trás-os-Montes e Alto Douro were used as reporting-style examples for narrative generation. Only the narrative text of each report was used; it contained no patient names, identification numbers or dates, and no images or other metadata were used. The authors translated the narratives from Portuguese into English and included them as examples in the prompts sent to GPT-4.1 for narrative generation and to DeepSeek-R1-0528 for alignment assessment. The five narratives are not included in the released dataset, the Zenodo record, the public code or the metadata. No participants were recruited and no identifiable patient data were used to generate or release the dataset; therefore, no ethics committee review was sought.

# RESULTS

## Synthetic corpus and released records

The dataset is deposited at Zenodo as a single versioned comma-separated values (CSV) file.[34]

- **updated_synthetic_dataset.csv** - comma-separated file with 1,000 rows and two released columns: **structured_report** and **free_text_report.**
- **structured_report** - JSON object serialised inside a CSV field. It contains four top-level sections: local_tumor_status, mesorectal_fascia_involement (spelling retained from the released dataset and code), lymph_nodes_and_tumor_deposits, and emvi.
- **free_text_report** - corresponding synthetic narrative primary-staging rectal MRI report generated from the structured record and corrected after automated audit where major mismatches were identified.

Supplementary Table S1 defines the 25 extraction targets and two auxiliary generation fields.

Supplementary Table S2 reports field distributions, missingness and unit heterogeneity and defines missing, not-applicable and null conventions.

## Audit and expert review

The DeepSeek-R1-0528 audit labelled 787 of the 1,000 pairs Perfect, 199 Minor issues and 14 Major issues. Only the 14 narratives with major issues were rewritten; the 199 narratives with minor issues (19.9% of pairs) were released without correction and may contain small discrepancies from their structured records.

The expert review was carried out on 20 pairs from a pre-release version of the corpus. All 20 were rated consistent between the structured record and the narrative, although the comments on one pair noted that the narrative attributed MRF involvement to the tumour while the record left the cause missing. Eighteen narratives were rated well written and 2 acceptable. Clinical plausibility was rated adequate in 4 pairs and inadequate in 16. In 15 of these, one or more findings were identified as implausible; in the remaining pair, the only comment confirmed the assigned rectal level. The most frequent reasons were the rectal level assigned relative to the upper tumour margin (n=5), sphincter invasion at the recorded distance from the anorectal junction (n=5) and MRF involvement in the peritonealised anterior zone above the reflection (n=3). Other comments concerned EMVI clock positions that differed within a narrative (n=2), invasion of the peritoneal reflection by tumours recorded below or above it (n=2) and missing laterality (n=2). The comments also noted that null values were ambiguous between absent and not reported; this was subsequently addressed for categorical fields with explicit “missing” and “not applicable” values, whereas numeric fields still use null for absent, unreported and structurally absent values (Supplementary Table S2 notes).

After review, the pipeline corrected EMVI clock positions, reflection relationships when the reflection or peritoneum is invaded, annular-tumour clock positions and sacral-fascia terminology. Structured records were corrected before final narrativisation, but the three most frequent issues remain. Rectal level, assigned from the distal border plus a fixed offset, differs from the segment containing most tumour in 240/941 records with both measurements. Sphincter invasion occurs with distal borders up to 1.5 cm from the anorectal junction; 65/184 invasion records with reported distances exceed 1.0 cm, beyond which the generation prompt suppresses sphincter statements. Of 147 records with MRF involvement above the reflection, 146 report a clock position and 81 place it between 9 and 3 o’clock. A revised generator addresses these issues but was not used for the released corpus or benchmark.

## Extraction performance

All extraction results refer to the pre-release corpus. Tables 1 and 2 summarise aggregate extraction performance for all 24 categorical and numeric fields and for the mandatory subset. Mean F1 ranged from 0.68 to 0.91 across the 24 categorical and numeric fields and from 0.70 to 0.91 across mandatory fields. Figures 4 and 5 show per-field F1 for all evaluated and mandatory fields.

**Table 1.** Extraction performance on the pre-release corpus across six models, all 24 categorical and numeric fields.

| Model | Mean Error Rate | Mean F1 | Mean Precision | Mean Recall |
| --- | --- | --- | --- | --- |
| **Gemini 2.0 Flash** | 0.05 | 0.90 | **0.91** | **0.91** |
| **Llama-3.2-3B-Instruct** | 0.18 | 0.68 | 0.72 | 0.68 |
| **Llama-3.1-8B-Instruct** | 0.08 | 0.82 | 0.85 | 0.81 |
| **Llama-3.3-70B-Instruct (4-bit)** | 0.04 | 0.87 | 0.88 | 0.87 |
| **Phi-4 (8-bit)** | **0.03** | **0.91** | **0.91** | **0.91** |
| **BioMistral-7B-DARE (8-bit)** | **0.03** | 0.89 | 0.90 | 0.90 |

Values are means across the 24 categorical and numeric fields; precision, recall and F1 are macro-averaged over the classes of each field, and the error rate is the proportion of records with a non-matching value. Bold marks the best value in each column.

**Table 2.** Extraction performance on the pre-release corpus across six models, mandatory subset.

| Model | Mean Error Rate | Mean F1 | Mean Precision | Mean Recall |
| --- | --- | --- | --- | --- |
| **Gemini 2.0 Flash** | 0.06 | **0.91** | **0.92** | **0.92** |
| **Llama-3.2-3B-Instruct** | 0.19 | 0.70 | 0.75 | 0.70 |
| **Llama-3.1-8B-Instruct** | 0.09 | 0.83 | 0.87 | 0.82 |
| **Llama-3.3-70B-Instruct (4-bit)** | 0.05 | 0.90 | 0.91 | 0.90 |
| **Phi-4 (8-bit)** | **0.03** | 0.89 | 0.89 | 0.90 |
| **BioMistral-7B-DARE (8-bit)** | 0.04 | 0.88 | 0.89 | 0.89 |

Values are means across the 20 mandatory fields; precision, recall and F1 are macro-averaged over the classes of each field, and the error rate is the proportion of records with a non-matching value. Bold marks the best value in each column.

Mean cosine similarity for structures with possible invasion ranged from 0.85 for Llama-3.2-3B-Instruct to 0.92 for Llama-3.3-70B-Instruct (4-bit): Phi-4 and BioMistral-7B-DARE scored 0.91, Llama-3.1-8B-Instruct 0.90 and Gemini 2.0 Flash 0.89 (Figure 6). Similarity depends on vector representation and does not establish exact agreement or clinical correctness; it is excluded from aggregate F1.

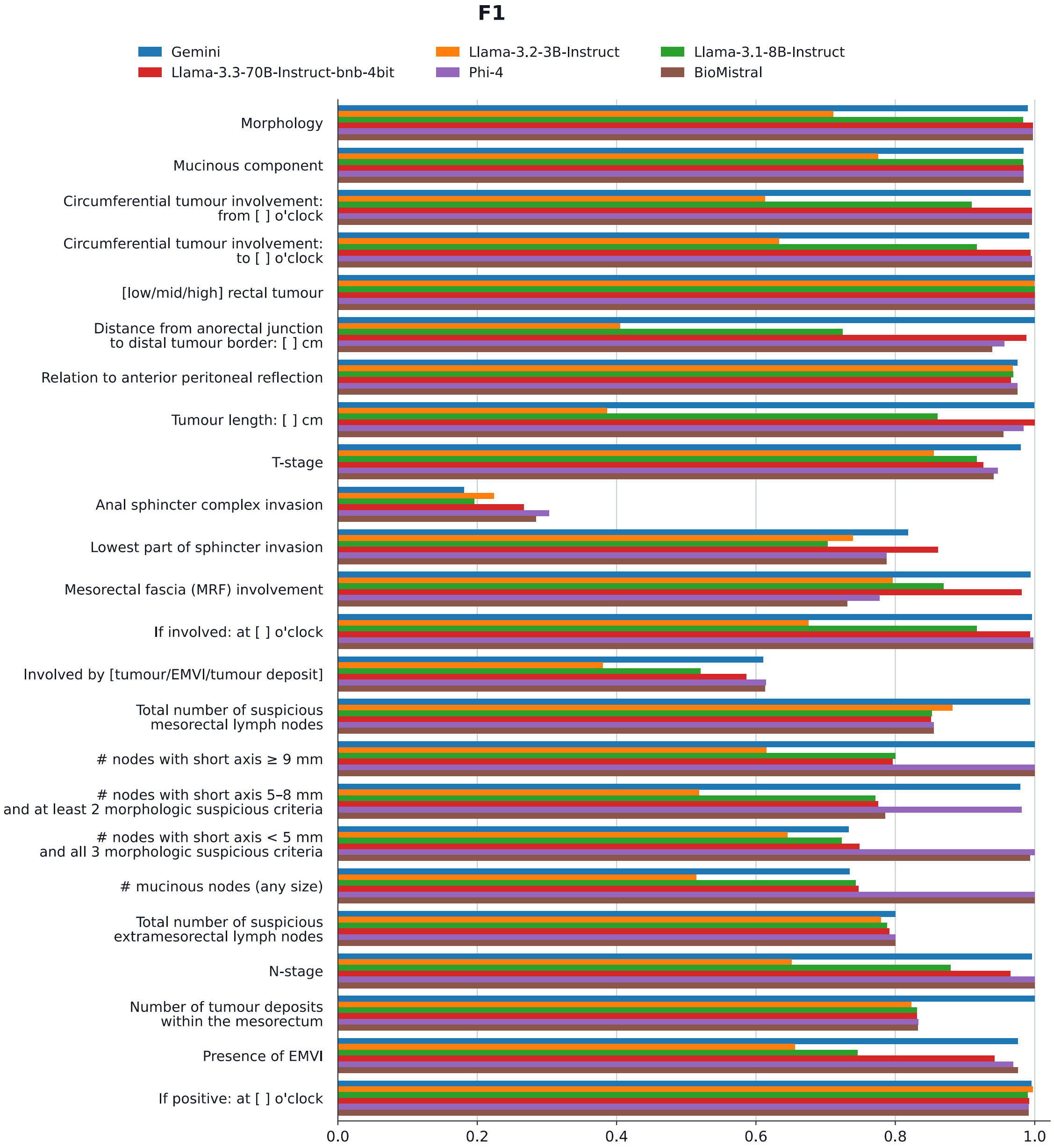

**Figure 4.** Per-field F1 of the six model configurations across the 24 categorical and numeric fields.

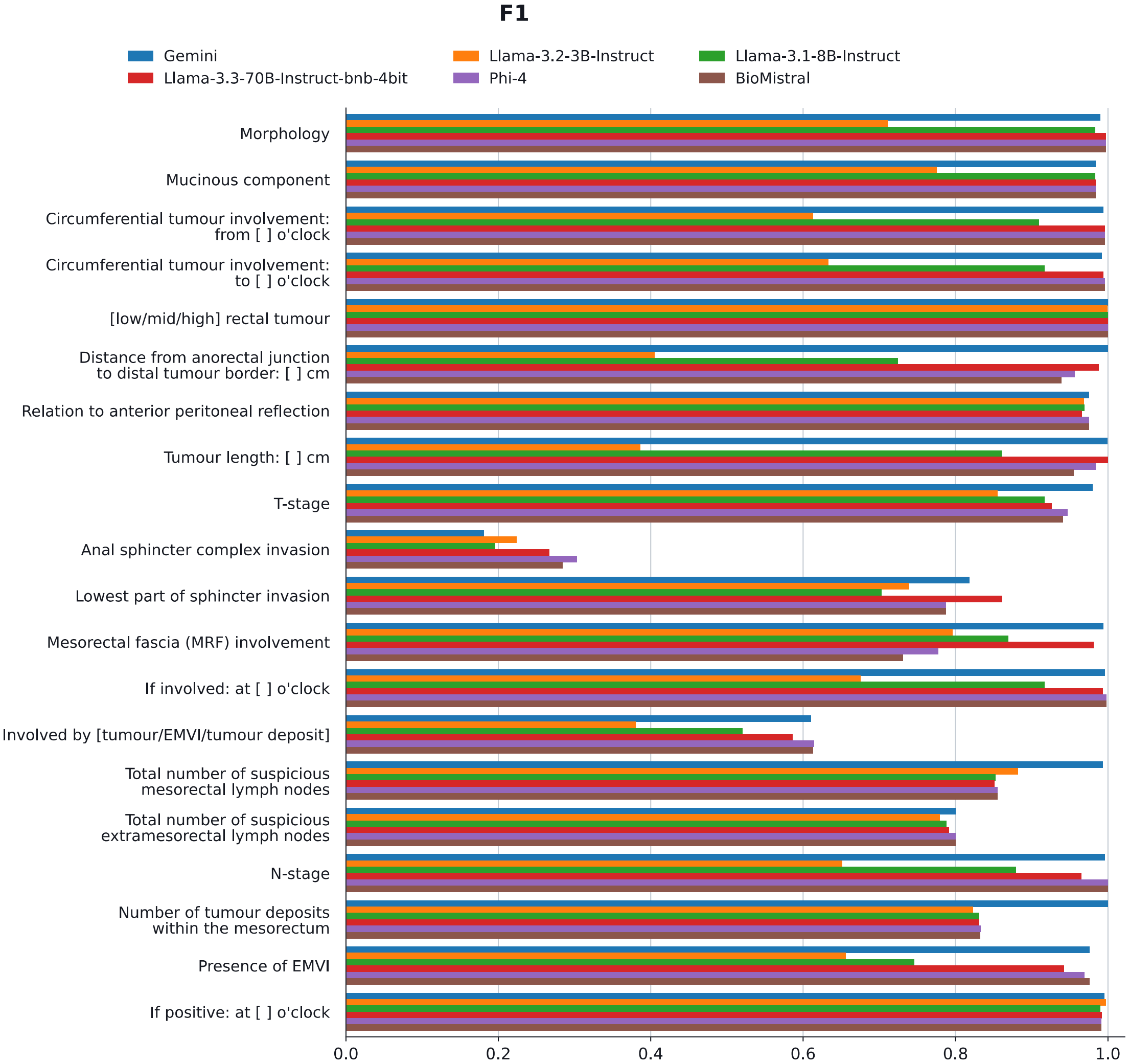

**Figure 5.** Per-field F1 of the six model configurations across the 20 mandatory fields.

## Performance under simulated reporting variation

The evaluation measures extraction from a corpus with simulated reporting variation introduced during Stage 2 (such as conditional field masking and unit heterogeneity). The best-performing models, Phi-4 and Gemini 2.0 Flash, achieved high F1 on standardised fields such as *Relation to anterior peritoneal reflection* and *[low/mid/high] rectal tumour*.

However, extraction performance across all models was lower on conditional and sparse fields, specifically *Anal sphincter complex invasion* and *Involved by [tumour/EMVI/tumour deposit]*. Lower scores may reflect field sparsity, omissions, ambiguity, or extraction errors; they do not establish that the simulated variation matches real clinical reports. These results support further evaluation of the corpus as a controlled stress-test resource, with realism requiring independent validation against radiologist-authored reports.

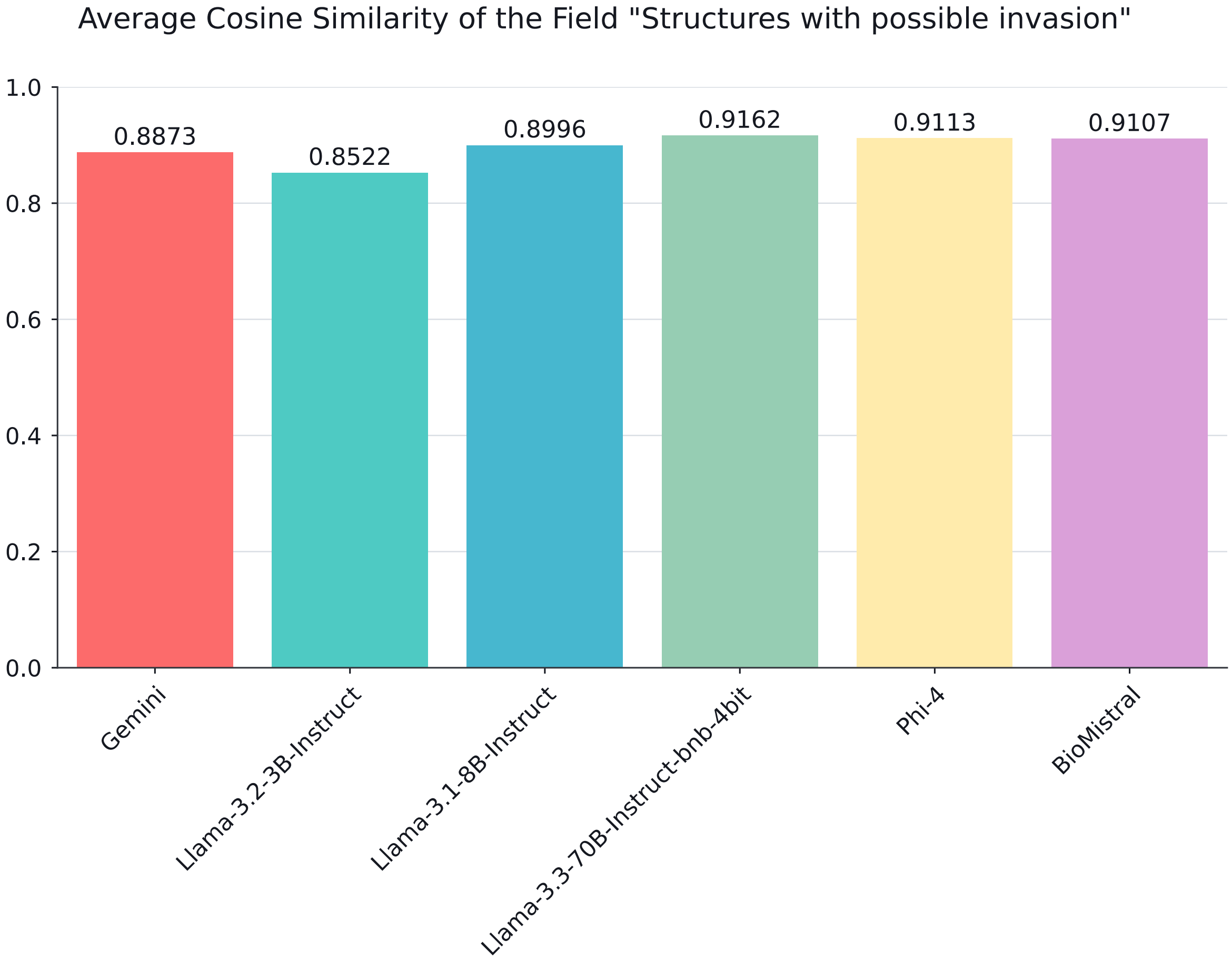

**Figure 6.** Average cosine similarity for the free-text field “structures with possible invasion” across the six models.

## DISCUSSION

The contribution of this work is a framework for generating auditable paired reporting scenarios and a formative benchmark of narrative-to-schema extraction. The generation rules, the diversification parameters, the prompts and the audit step are open and editable, so the corpus can be regenerated with different marginals, schemas, languages or tumour sites rather than used only as a fixed file.

In the proposed workflow, extracted fields and source sentences would support radiologist verification before sign-off. Undocumented fields would prompt confirmation or completion, preserving the radiologist’s role as image interpreter. This workflow was not implemented or prospectively evaluated.

Narrative extraction complements image-based models: it structures documented interpretations, whereas VLMs may eventually flag image findings omitted from reports. These tasks address different workflow stages.

## Limitations

The principal limitation is the absence of validation on real clinical narratives. Agreement with generated labels characterises performance within the distribution produced by the generation pipeline, and the reported F1 values should not be read as accuracy on hospital reports.

The audit step is a second limitation and may flatter the benchmark. Narratives judged to disagree with the structured record were rewritten, which removes precisely the narrative-schema divergences that make extraction difficult. In the released corpus only 14 narratives (1.4%) were rewritten, bounding the effect on a field’s error rate at 0.014; the benchmark used the earlier pipeline’s audit, and extraction before and after correction has not been compared (pre-correction narratives: generated_datasets/ds_assessment_results.csv). The audit labels were not validated against human judgement. Conversely, the 199 released narratives with minor issues were not corrected and add label noise.

A single expert reviewed the rules and 20 purposively selected pre-release pairs, identifying implausible findings in 15. The three most frequent issues (rectal level, sphincter invasion relative to distal-border distance, and anterior MRF involvement above the reflection) remain in the release. Tumour length–stage relationships and missingness and conversion rates are modelling assumptions, not clinical estimates. Sampling over-represents advanced disease (458 T4 and 521 EMVI-positive records), precluding interpretation as clinical case mix. Rewriting zero counts as null conflates absent and unreported findings. Extraction results are single runs without confidence intervals, obtained on the pre-release corpus and not repeated on the released file, whose corrected rules and regenerated narratives may change the scores. Google retired Gemini 2.0 Flash on 1 June 2026,[35] preventing exact repetition of that comparison. OpenAI has deprecated the gpt-4.1-2025-04-14 snapshot,[23] and DeepSeek discontinued the deepseek-reasoner identifier on 24 July 2026,[36] so regenerating the corpus requires substitute models. Open-weight reproduction requires the same weights, software and evaluation configuration.

Finally, although the released records are synthetic, five real anonymised reports informed narrative style; synthetic generation alone does not prove the absence of memorisation, and the exemplar texts are not distributed with the code. In a word-level comparison of each released narrative with the five exemplars, the longest shared sequence was 11 consecutive words of imaging-technique boilerplate, and no narrative shared a sequence of 12 or more words with any exemplar.

## Reuse and future evaluation

Primary reuse scenarios:

- Benchmarking schema-constrained extractors (open-weight LLMs running on premises) on 25 clinically grounded fields.
- Fine-tuning domain-adapted LLMs for rectal cancer report structuring, using the paired structured/narrative pairs as supervision.
- Stress-testing pipelines against simulated reporting variation (missingness, nulls, unit heterogeneity).

- Adapting the generator: Stage 1 rules are editable Python; users can re-run the generator with new rules or new marginals for other institutions, languages, or tumour sites.

The dataset is synthetic and is not a substitute for real patient data; it must not be used to derive clinical conclusions about prevalence, outcome, or treatment effect.

## CONCLUSION

We present an audited synthetic corpus of 1,000 paired rectal cancer MRI reporting scenarios and a formative benchmark of narrative-to-schema extraction, in which three open-weight models performed close to a proprietary baseline. The resource is openly available and regenerable, and the natural next step is evaluation on real, de-identified radiologist-authored reports with human-adjudicated fields.

## ACKNOWLEDGEMENTS

The authors thank the Digital Surgery LAB at the Champalimaud Foundation for computational support and Unidade Local de Saúde de Trás-os-Montes e Alto Douro for access to anonymised reports, translated for the narrativisation prompt.

A generative AI tool, Claude (Anthropic; Claude Opus 4.8 and 5.5, used June–December 2026), was used during preparation of this manuscript for language editing and formatting, and for drafting revisions to the Methods, Results and Limitations in response to internal review. The authors reviewed and verified all output and take full responsibility for the content. ChatGPT (OpenAI; December 2026) was used to shorten this revision and check journal requirements.

## COMPETING INTERESTS

The authors declare no competing interests.

## FUNDING

The authors received no funding for this work.

## AUTHOR CONTRIBUTIONS

**M.B.** Formal analysis, Methodology, Software, Validation, Writing – original draft. **A.M.S.** Data curation, Validation. **J.A.** Conceptualization, Supervision. **P.G.** Validation, Resources. **J.S.** Conceptualization, Resources, Supervision, Writing – review & editing. All authors reviewed and approved the final manuscript.

## DATA AVAILABILITY

Zenodo provides the versioned dataset under CC BY 4.0:[34] updated_synthetic_dataset.csv contains 1,000 pairs in structured_report (JSON) and free_text_report columns. Supplementary Tables S1 and S2 define fields and distributions; the Supplementary Material includes a Python loading example.

The release supports FAIR (Findable, Accessible, Interoperable, Reusable) principles through a persistent identifier, open licence and reusable tabular format.[37] Code is licensed under MIT.

# CODE AVAILABILITY

The generation framework is available at https://github.com/whatswrongwithyourmitochondria/rectal-cancer-synthetic-dataset, including generation and diversification notebooks, narrativisation and audit scripts, prompts, intermediate artefacts, expert assessments and dependencies. Its generator is a revised version and its JSONL files come from a separate run; neither reproduces the released pairs.

The llm_benchmark_example/ directory provides an example zero-shot Outlines notebook, extraction prompt and Pydantic output schema; synthetic few-shot examples are provided in examples.csv.

# SUPPLEMENTARY MATERIAL

*An Audited LLM Framework and Synthetic Text Dataset for Structuring Rectal Cancer MRI Narratives*

Contents: Supplementary Table S1 (data dictionary for the structured reporting template); Supplementary Table S2 (distribution of the released structured fields, with notes); minimal Python loading example; Supplementary Text S1 (radiological context supplied to the report generation model); Supplementary Table S3 (identity, access and settings of the eight models used for generation, audit and extraction). The completed REFINE reporting checklist is provided as a separate supplementary file.

**Supplementary Table S1. Data dictionary for the structured reporting template. Fields in bold (13 and 23) are auxiliary generation variables, not released extraction targets**

| # | Domain | Field (JSON key) | Template label | Definition | Data type | Allowed values / range |
|---|---|---|---|---|---|---|
| 1 | **Local tumour status** | morphology | Morphology | Macroscopic growth pattern of the primary tumour. | Cat (string) | polypoid; semi-annular; annular; missing |
| 2 | | mucinous_component | Mucinous component | Presence of a mucinous component within the tumour on T2-weighted imaging. | Cat (string) | yes; no; missing |
| 3 | | circumferential_tumor_involvement_start | Circumferential tumour involvement: from [ ] o'clock | Clock-face position of one edge of the tumour's circumferential extent (axial plane). | Int | 1-12; null if annular or missing |
| 4 | | circumferential_tumor_involvement_end | Circumferential tumour involvement: to [ ] o'clock | Clock-face position of the other edge of the tumour's circumferential extent. | Int | 1-12; null if annular or missing |
| 5 | | rectal_tumor_location_in_rectum | [low/mid/high] rectal tumour | Vertical level of the tumour within the rectum. | Cat (string) | low; mid; high |
| 6 | | distance_from_anorectal_junction_to_distal_tumor_border_cm | Distance from anorectal junction to distal tumour border: [ ] cm | Distance from the anorectal junction to the most distal edge of the tumour. | Float | 0.1-11.5 cm |
| 7 | | relation_to_anterior_peritoneal_reflection | Relation to anterior peritoneal reflection | Position of the tumour relative to the anterior peritoneal reflection. | Cat (string) | below; at the level of; above; missing |
| 8 | | tumor_length_cm | Tumour length: [ ] cm | Craniocaudal length of the primary tumour. | Float | ~0.5-7.7 cm |
| 9 | | t_stage | T-stage | Local T category (MRI-based TNM). | Cat (string) | T1_2; T3a; T3b; T3c; T3d; T4a; T4b; missing |

| # | Domain | Field (JSON key) | Template label | Definition | Data type | Allowed values / range |
|---|---|---|---|---|---|---|
| 10 | | invaded_structures | If T4b, structures with possible invasion: [ ] | Structure(s) with possible invasion: peritoneum or peritoneal reflection for T4a; adjacent organ(s), with laterality, for T4b. | String (free text) | free text; “ ” when not T4 and for T4b staged by external sphincter invasion (n = 14); missing |
| 11 | | sphincter_complex_invasion | Anal sphincter complex invasion | Extent of invasion into the anal sphincter complex. | Cat (string) | no; yes, internal sphincter only; yes, internal sphincter + intersphincteric plane; yes, internal + external sphincter; missing |
| 12 | | lowest_part_of_sphincter_invasion | Lowest part of sphincter invasion | Lowest third of the anal canal reached by sphincter invasion. | Cat (string) | upper; middle; distal; not applicable; missing |
| 13 | **Mesorectal fascia involvement** | **shortest_distance_to_MRF_mm** | - | Shortest measured distance from the involving process to the mesorectal fascia. | Float | float; null when not applicable |
| 14 | | margin | Mesorectal fascia (MRF) involvement | Mesorectal fascia margin status | Cat (string) | clear(> 1 mm); involved(<= 1 mm); missing |
| 15 | | circumferential_location_of_shortest_distance | If involved: at [ ] o'clock | Clock-face position of the shortest tumour-to-MRF distance. | Int | 1-12; null when clear/not applicable or missing |
| 16 | | involved_by | Involved by [tumour/EMVI/tumour deposit] | Structure responsible for MRF involvement when present. | Cat (string) | tumor; EMVI; tumor deposit; missing; not applicable |
| 17 | **Lymph nodes and tumour deposits** | regional_total_suspicious_mesorectal_nodes | Total number of suspicious mesorectal lymph nodes | Total count of suspicious mesorectal (regional) lymph nodes. | Int | 1–5; null when absent or missing |
| 18 | | nodes_short_axis_ge_9mm | # nodes with short axis ≥ 9 mm | Count of mesorectal nodes with short axis ≥ 9 mm. | Int | 1–3; null when absent or missing |
| 19 | | nodes_from_5_to_8mm_with_2_morphologic_criteria | # nodes with short axis 5–8 mm and at least 2 morphologic suspicious criteria | Count of mesorectal nodes 5–8 mm short axis meeting ≥ 2 morphological criteria. | Int | 1–3; null when absent or missing |
| 20 | | nodes_5mm_with_all_3_morphologic_criteria | # nodes with short axis < 5 mm and all 3 morphologic suspicious criteria | Count of mesorectal nodes < 5 mm short axis meeting all 3 morphological criteria. | Int | 1–2; null when absent or missing |
| 21 | | mucinous_nodes_any_size | # mucinous nodes (any size) | Count of mucinous mesorectal nodes of any size. | Int | 1–2; null when absent or missing |
| 22 | | regional_total_suspicious_extramesorectal_nodes | Total number of suspicious extramesorectal lymph nodes | Total count of suspicious extramesorectal lymph nodes. | Int | 1–3; null when absent or missing |
| 23 | | **extramesorectal_location** | - | Anatomical location (with laterality) of suspicious extramesorectal nodes. | String | free text; empty when none |
| 24 | | n_stage | N-stage | Regional nodal N category. | Cat (string) | N0; N1; N2; missing |
| 25 | | tumor_deposits_within_mesorectum | Number of tumour deposits within the mesorectum | Count of tumour deposits within the mesorectum. | Int | 1–4; null when absent or missing |
| 26 | **Extramural vascular invasion (EMVI)** | presence_of_emvi | Presence of EMVI | Presence of extramural vascular invasion. | Cat (string) | yes; no; missing |
| 27 | | emvi_clock_position | If positive: at [ ] o'clock | Clock-face position of EMVI when present. | Int | 1-12; null when no EMVI or missing |

# Supplementary Table S2. Distribution of the 25 released structured fields across the 1,000 synthetic rectal cancer MRI staging records. Field names are the ESGAR template labels

| Template field (ESGAR alias) | Categories | N |
| --- | --- | ---: |
| **Local tumour status** | | |
| Morphology | polypoid / semi-annular / annular / missing | 422 / 465 / 63 / 50 |
| Mucinous component | yes / no / missing | 400 / 590 / 10 |
| Circumferential tumour involvement: from [ ] o’clock | 1-12 o’clock / annular / null (missing) | 905 / 63 / 32 |
| Circumferential tumour involvement: to [ ] o’clock | 1-12 o’clock / annular / null (missing) | 905 / 63 / 32 |
| [low/mid/high] rectal tumour | low / mid / high | 318 / 247 / 435 |
| Distance from anorectal junction to distal tumour border: [ ] cm | reported / null (missing); median (range) | 970 / 30; 5.6 (0.1-11.5) |
| Relation to anterior peritoneal reflection | above / at the level of / below / missing | 424 / 66 / 482 / 28 |
| Tumour length: [ ] cm | reported / null (missing); median (range) | 970 / 30; 3.25 (0.5-7.7) |
| T-stage | T1_2 / T3a / T3b / T3c / T3d / T4a / T4b / missing | 119 / 80 / 129 / 73 / 122 / 127 / 331 / 19 |
| If T4b, structures with possible invasion: [ ] | “ ” / [invaded structure] / missing | 547 / 447 / 6 |
| Anal sphincter complex invasion | no / internal only / internal+intersphincteric / internal+external / missing | 801 / 25 / 103 / 62 / 9 |
| Lowest part of sphincter invasion | not applicable / upper / middle / distal / missing | 806 / 67 / 63 / 55 / 9 |
| **Mesorectal fascia (MRF) involvement** | | |
| Mesorectal fascia (MRF) involvement | clear (>1 mm) / involved (≤1 mm) / missing | 564 / 406 / 30 |
| If involved: at [ ] o’clock | reported / not reported | 397 / 603 |
| Involved by [tumour/EMVI/tumour deposit] | not applicable / tumor / EMVI / tumor deposit / missing | 564 / 286 / 58 / 50 / 42 |
| **Lymph nodes and tumour deposits** | | |
| Total number of suspicious mesorectal lymph nodes | reported / null; median (IQR) | 575 / 425; 2 (1-3) |
| # nodes with short axis ≥ 9 mm | reported / null | 191 / 809 |
| # nodes with short axis 5–8 mm, ≥2 morphologic criteria | reported / null | 201 / 799 |
| # nodes with short axis < 5 mm, all 3 morphologic criteria | reported / null | 87 / 913 |

| Template field (ESGAR alias) | Categories | N |
|---|---|---:|
| # mucinous nodes (any size) | reported / null | 143 / 857 |
| Total number of suspicious extramesorectal lymph nodes | reported / null | 300 / 700 |
| N-stage | N0 / N1 / N2 / missing | 213 / 531 / 226 / 30 |
| Number of tumour deposits within the mesorectum | 1 / 2 / 3 / 4 / none (null) | 89 / 103 / 95 / 87 / 626 |
| **Extramural vascular invasion (EMVI)** | | |
| Presence of EMVI | yes / no / missing | 521 / 449 / 30 |
| If positive: at [ ] o’clock | reported / not reported | 521 / 479 |
| **Stage-2 diversification: unit heterogeneity (cm -> mm)** | | |
| Distance from anorectal junction to distal border | converted / not converted (of 970) | 372 (38.4%) / 598 |
| Tumour / craniocaudal length | converted / not converted (of 970) | 414 (42.7%) / 556 |
| Records with ≥1 converted measurement | of 1000 records | 632 (63.2%) |
| two / one / no conversions | per record | 154 / 478 / 368 |

Notes to Supplementary Table S2. The structured-field rows each sum to 1,000. The conversion rows sum to 970, because the 30 records with a null value in that field cannot be converted and are excluded. In categorical fields, “missing” is the explicit sentinel written by the Stage-2 diversification step for a value that is not reported, and “not applicable” marks a structurally absent value (the lowest level of sphincter invasion when there is no sphincter invasion; the cause of MRF involvement when the MRF is clear); the invaded-structures field is an empty string when no invaded structure is recorded. Of the nine records with missing sphincter invasion status, five had the lowest level coded as “not applicable”, two as “upper” and two as “middle”. Of the 190 records with documented sphincter invasion, nine had a missing level. Categorical fields are never null. Numeric fields have no sentinel, so null covers three cases: a structurally absent value (e.g. no clock position when EMVI is absent, no circumferential start/end for the 63 annular tumours), a count of zero (Stage 2 rewrote zero counts as null, so no count field contains 0) and a value that is not reported. Unit heterogeneity: with probability 0.4 per field, the distance and tumour-length values are rendered in millimetres (value × 10) when the narrative is written; the released schema specifies centimetres, so a report may state “8 mm above the anorectal junction” against a stored value of 0.8 cm.

Minimal loading example (Python, pandas)

```python
import json
import pandas as pd

df = pd.read_csv('updated_synthetic_dataset.csv')
structured_report = json.loads(df.loc[0, 'structured_report'])
free_text_report = df.loc[0, 'free_text_report']

print("First Structured Report:")
print(json.dumps(structured_report, indent=2))
print("\nFirst Free Text Report:")
print(free_text_report)
```

## Supplementary Text S1. Radiological context supplied to the report generation model

The text below reproduces the CONTEXT block in prompts/gpt4_prompt.py verbatim, including its original wording and Markdown notation. It was inserted into the report generation prompt under RADIOLOGICAL CONTEXT. The block contains anatomical and pathological descriptions, T-stage and N-stage lexicons, and dictation guidance. The five anonymised report exemplars were supplied separately under EXAMPLES and are not included in this context block.

## KEY ANATOMIC & PATHOLOGIC ELEMENTS ##

**Morphology**:

- Polypoid: A discrete intraluminal mass on a stalk or broad base, protruding ≤ 90° of the bowel circumference. Its core is typically intermediate-T2 signal, similar to ordinary adenocarcinoma, and flow-void vessels may sometimes be visible in the pedicle.
- Semi-annular: A crescent-shaped mural thickening occupying ~50–75% of the lumen. The outer border is usually smooth, while the inner border bulges into the lumen. Intermediate-T2 tissue may show spicules extending into mesorectal fat when the tumor is ≥ T3.
- Annular: This describes a circumferential tumor that involves the entire circumference of the bowel covering the whole 360 degrees.

**Composition**:

- Solid: (Implied for polypoid and semi-annular morphologies described above).
- Mucinous: Bulky, lobulated tumour with very high T2 signal (similar to fluid) caused by ≥ 50% extracellular mucin; low–attenuation on DWI/ADC; may dissect through the wall and shows peripheral or septal enhancement after contrast; classically responds poorly to chemoradiation.

**Clock-face extent & circumference**, e.g., “posterior 5–8 o’clock”.

- **CRITICAL:** Clock spans run clockwise from start to end, wrapping from 12 to 1.

Preserve their order: 7 to 8 o'clock is a short arc, while 8 to 7 o'clock is the long wrapping arc.

**Tumour height & segment** e.g. low/mid/high tumors and distance from anorectal junction:

the lower pole of the tumour can also be referred as distal tumour boundary or lower tumour border.

**Sphincter Complex Invasion (for low rectal tumours)**:

* Anal sphincter complex invasion: [No/Involves internal sphincter only/+ intersphincteric plane/+ external sphincter].

for early tumor (T1_2) it can be - Involves internal sphincter only/+ intersphincteric plane.

* If yes, lowest part of invasion [upper/middle/distal] of anal canal.
* Note: External sphincter involvement is T4b. Internal sphincter involvement has surgical implications but does not impact T-stage.

**Mesorectal Fascia (MRF) Involvement**: [clear (> 1 mm)/involved (≤ 1 mm)].
* MRF involvement may be caused by tumour, an irregular node, a tumour deposit, or EMVI.
* If involved: at [ ] o’clock by [tumour/irregular node/tumour deposit/EMVI].

**Extramural Depth (for T3 staging)**:
* T3a (<1 mm).
* T3b (1–5 mm).
* T3c (>5–15 mm).
* T3d (>15 mm).

**Lymph Nodes**:
* Total number of suspicious mesorectal lymph nodes.

if there are specific lymph nodes withing this group that are present - mention them.
* Total number of suspicious extramesorectal lymph nodes: [ ] [obturator/internal iliac lymph node], e.g. lateral internal-iliac/obturator ≥ 7 mm

**Tumour Deposits**:
* Number of tumour deposits within the mesorectum.

**Extramural Vascular Invasion (EMVI)**:
* Presence of EMVI: [yes/no], serpiginous intermediate-T2 tumour within veins.
* If positive: at [ ] o’clock.

## T-STAGE MRI LEXICON ##

**T1_2**: Confined within the muscularis propria, without extramural extension.

**T3**: Spiculated intermediate-signal extension into mesorectal fat measuring __ mm.

**T4a**: Breaches the visceral peritoneum/anterior reflection (only if anterior/lateral tumour above the anterior peritoneal reflection).

**T4b**: Direct invasion of [organ/structure].

## N-STAGE MRI LEXICON ##

**N0**: No suspicious regional lymph nodes.

**N1**: 1-3 suspicious regional lymph nodes.

**N2**: 4 and more suspicious regional lymph nodes.

**Tumor Deposits**, irregular perivascular nodules without hilum, presence can only change N0 to N1, it doesn't sum up with total lymph nodes count.

## DICTATION STYLE POINTERS ##

* Use short, active sentences; start with lesion overview, then anatomic detail.
* Quantify (cm, mm, clock-face) before qualifiers (e.g., “…with spiculated 8 mm extramural spread”).
* Reserve adjectives: “thin hypointense line”, “serpiginous intermediate signal”, “irregular lobulated node”.
* Always link finding to consequence: “MRF involved at 0.6 mm → high risk for local recurrence.”.
* Close impression with a management-oriented statement and cTNM staging. For example: “Locally advanced, high-risk features (MRF+, EMVI+) - recommend long-course chemoradiotherapy before TME.”.

**Supplementary Table S3.** Identity, access and settings of the eight models used for generation, audit and extraction[a]

| Model (developer) and role | Identifier used | Release date[b] | Knowledge cutoff[b] | Architecture; parameters | Context window / maximum output (tokens) | Access and hosting | Quantisation; precision | Decoding settings | Licence |
|---|---|---|---|---|---|---|---|---|---|
| **GPT-4.1 (OpenAI)**<br>Narrative generation (Stage 3) | gpt-4.1-2025-04-14 (fixed snapshot) | 14 Apr 2025 | 1 Jun 2024 | Not disclosed by developer | 1,047,576 / 32,768 | OpenAI API; provider-hosted | Not applicable (provider-hosted) | temperature 0.3; top_p 0.95; max_tokens 550; no seed | Proprietary |
| **DeepSeek-R1-0528 (DeepSeek)**<br>Alignment audit and correction (Stage 4) | deepseek-reasoner (API alias), serving DeepSeek-R1-0528 at the time of use[c] | 28 May 2025 | Not disclosed | Mixture-of-experts Transformer; 671B total, 37B activated per token | 128K (model card) | DeepSeek API; provider-hosted[d] | Not applicable (provider-hosted) | Provider defaults (no temperature, top_p or token limit set); one assessment call per pair; one correction call per Major issues pair | R1 weights MIT; API under provider terms |
| **Gemini 2.0 Flash (Google)**<br>Proprietary extraction baseline | gemini-2.0-flash (Gemini API) | 5 Feb 2025 (shut down 1 Jun 2026) | Aug 2024 | Not disclosed by developer | 1,048,576 / 8,192 | Gemini API; provider-hosted | Not applicable (provider-hosted) | Provider defaults; structured output (response_mime_type application/json; response_schema RectalCancerReport) | Proprietary |
| **Llama-3.2-3B-Instruct (Meta)**<br>Open-weight extraction | meta-llama/Llama-3.2-3B-Instruct (Hugging Face) | 25 Sep 2024 | Dec 2023 | Decoder-only Transformer, grouped-query attention; 3.21B | 128K | Local weights; on premises[e] | None; precision not recorded | JSON-schema-constrained decoding with the Outlines 0.x greedy sampler; seed not applicable; maximum new tokens not recorded[e] | Llama 3.2 Community Licence |
| **Llama-3.1-8B-Instruct (Meta)**<br>Open-weight extraction | meta-llama/Llama-3.1-8B-Instruct (Hugging Face) | 23 Jul 2024 | Dec 2023 | Decoder-only Transformer, grouped-query attention; 8B | 128K | Local weights; on premises[e] | None; precision not recorded | JSON-schema-constrained decoding with the Outlines 0.x greedy sampler; seed not applicable; maximum new tokens not recorded[e] | Llama 3.1 Community Licence |
| **Llama-3.3-70B-Instruct (Meta)**<br>Open-weight extraction | unsloth/Llama-3.3-70B-Instruct-bnb-4bit (Hugging Face; pre-quantised copy of meta-llama/Llama-3.3-70B-Instruct) | 6 Dec 2024 | Dec 2023 | Decoder-only Transformer, grouped-query attention; 70B | 128K | Local weights; on premises[e] | 4-bit NF4 with double quantisation, bfloat16 compute (bitsandbytes) | JSON-schema-constrained decoding with the Outlines 0.x greedy sampler; seed not applicable; maximum new tokens not recorded[e] | Llama 3.3 Community Licence |

| Model (developer) and role | Identifier used | Release date[b] | Knowledge cutoff[b] | Architecture; parameters | Context window / maximum output (tokens) | Access and hosting | Quantisation; precision | Decoding settings | Licence |
|---|---|---|---|---|---|---|---|---|---|
| **Phi-4 (Microsoft)**<br>Open-weight extraction | microsoft/phi-4 (Hugging Face) | 12 Dec 2024 | Jun 2024 | Dense decoder-only Transformer; 14B | 16K | Local weights; on premises[e] | 8-bit LLM.int8 (bitsandbytes) | JSON-schema-constrained decoding with the Outlines 0.x greedy sampler; seed not applicable; maximum new tokens not recorded[e] | MIT |
| **BioMistral-7B-DARE (Labrak et al.)**<br>Open-weight extraction | BioMistral/BioMistral-7B-DARE (Hugging Face) | Feb 2024 (preprint 15 Feb 2024) | Not stated (continued pretraining on PubMed Central Open Access) | Mistral-7B architecture; DARE-TIES merge of BioMistral-7B and Mistral-7B-Instruct-v0.1; 7B | Trained on 2,048-token sequences | Local weights; on premises[e] | 8-bit LLM.int8 (bitsandbytes) | JSON-schema-constrained decoding with the Outlines 0.x greedy sampler; seed not applicable; maximum new tokens not recorded[e] | Apache-2.0 |

[a] All models were used without weight updates, through single-turn, stateless calls: one call per record per model and step (for DeepSeek, one assessment call per pair plus one correction call per Major issues pair), with no conversation history or memory carried between records. All inputs and outputs were English text; other languages were not evaluated.

[b] From the developers' model documentation, accessed 14 December 2026. “Not disclosed” or “Not stated” means the developer does not publish the value.

[c] deepseek-reasoner is an alias whose underlying model changed over time: DeepSeek-R1 from 20 January 2025, DeepSeek-R1-0528 from 28 May 2025, DeepSeek-V3.1 (thinking mode) from 21 August 2025, V3.1-Terminus from 22 September 2025, V3.2-Exp from 29 September 2025, V3.2 from 1 December 2025 and V4-Flash (thinking mode) from 24 April 2026. The alias was discontinued on 24 July 2026. The audit used DeepSeek-R1-0528, so it ran between 28 May and 20 August 2025.

[d] DeepSeek's privacy policy states that it stores collected information on servers in the People's Republic of China. The prompts included the five anonymised exemplar narratives.

[e] Extraction was run in 2025 on a pre-release version of the corpus, on one NVIDIA RTX A6000 graphics processing unit (48 GB) in a Docker container, with Hugging Face Transformers, bitsandbytes and Outlines 0.x; exact library versions were not recorded. Mean time per report, measured with few-shot prompts: Llama-3.2-3B-Instruct 19.2 s, Llama-3.1-8B-Instruct 27.2 s, Llama-3.3-70B-Instruct (4-bit) 57.1 s, Phi-4 (8-bit) 80 s, BioMistral-7B-DARE (8-bit) 61 s; building the Outlines processor took 10.9 to 31 s per model.

# REFINE

**Reporting Checklist for Foundation and Large Language Models**

| No | Item ⓘ | Reported ⓘ | Location (if Yes/Partial) |
|---|---|---|---|
| **1. Model Specification** | | | |
| 1.1 | Model name, vendor/developer, version/identifier, release date, and training/knowledge cutoff date | ◉ Yes ○ Partial ○ No ○ N/A | p5–6, 26 |
| 1.2 | Model architecture and key characteristics | ◉ Yes ○ Partial ○ No ○ N/A | p26–27 |
| 1.3 | Model pretraining, post-training, and inference-time adaptation strategy | ◉ Yes ○ Partial ○ No ○ N/A | p2,5–7,27 |
| 1.4 | Modality support details (input and output) and limitations | ◉ Yes ○ Partial ○ No ○ N/A | p26–27 |
| 1.5 | Language capabilities | ◉ Yes ○ Partial ○ No ○ N/A | p5, 27 |
| 1.6 | Model access | ◉ Yes ○ Partial ○ No ○ N/A | p5–6, 26 |
| 1.7 | Sharing of code, data, and model artifacts | ○ Yes ◉ Partial ○ No ○ N/A | p7, 14–15 |
| 1.8 | Computational requirements | ◉ Yes ○ Partial ○ No ○ N/A | p6, 27 |
| **2. Prompt Design** | | | |
| 2.1 | Prompt engineering protocol with versioning | ○ Yes ◉ Partial ○ No ○ N/A | p6, 8 |

| No | Item ⓘ | Reported ⓘ | Location<br>(if Yes/Partial) |
| --- | --- | --- | --- |
| 2.2 | Prompting strategy, format, and length | ◉ Yes ○ Partial<br>○ No ○ N/A | p5–6, 22 |
| 2.3 | Prompt modality, language, technical input specification, and full content | ○ Yes ◉ Partial<br>○ No ○ N/A | p5–6,15,22 |
| 2.4 | Integration of relevant patient clinical context | ○ Yes ○ Partial<br>○ No ◉ N/A | Page/Secti |
| 2.5 | Interaction style and session memory policy | ◉ Yes ○ Partial<br>○ No ○ N/A | p5–6, 27 |
| 2.6 | Output handling | ◉ Yes ○ Partial<br>○ No ○ N/A | p5–6, 8 |
| **3. Stochasticity Control** | | | |
| 3.1 | Generation parameters | ○ Yes ◉ Partial<br>○ No ○ N/A | p5–6, 26 |
| 3.2 | Prompt operator characteristics and number of prompt attempts | ○ Yes ◉ Partial<br>○ No ○ N/A | p5–6,13,27 |
| 3.3 | Output selection | ◉ Yes ○ Partial<br>○ No ○ N/A | p5, 8, 13 |
| **4. Dataset Integrity** | | | |
| 4.1 | Dataset name, version, access type, source citation, license, and compliance statement | ○ Yes ◉ Partial<br>○ No ○ N/A | p7, 14, 17 |
| 4.2 | Dataset origin | ◉ Yes ○ Partial<br>○ No ○ N/A | p3, 7 |
| 4.3 | Ethics and consent statements | ◉ Yes ○ Partial<br>○ No ○ N/A | p7 |

| No | Item ⓘ | Reported ⓘ | Location<br>(if Yes/Partial) |
| --- | --- | --- | --- |
| 4.4 | Prior dataset usage and publication date | ◉ Yes ○ Partial<br>○ No ○ N/A | p6, 8, 17 |
| 4.5 | Dataset composition and data synthesis details | ◉ Yes ○ Partial<br>○ No ○ N/A | p3–5, 8 |
| 4.6 | Sample characteristics and representational bias analysis | ◉ Yes ○ Partial<br>○ No ○ N/A | p4, 13, 20 |
| 4.7 | Reference standard and annotator qualifications | ◉ Yes ○ Partial<br>○ No ○ N/A | p3,6,8,13 |
| 4.8 | Preprocessing and data pairing/registration | ◉ Yes ○ Partial<br>○ No ○ N/A | p4, 7 |
| 4.9 | Missing data extent, mechanism, and handling | ◉ Yes ○ Partial<br>○ No ○ N/A | p4, 13, 20 |
| 4.10 | Separation of training, fine-tuning, internal testing, and external testing datasets | ○ Yes ◉ Partial<br>○ No ○ N/A | p2, 6 |
| **5. Output Evaluation** | | | |
| 5.1 | Output evaluation method and performance metrics | ◉ Yes ○ Partial<br>○ No ○ N/A | p6–10 |
| 5.2 | Human evaluator characteristics and reliability analysis | ○ Yes ◉ Partial<br>○ No ○ N/A | p3, 6, 13 |
| 5.3 | Statistical analysis of evaluation results | ○ Yes ◉ Partial<br>○ No ○ N/A | p6–7, 13 |
| 5.4 | Subgroup performance and output bias assessment | ○ Yes ◉ Partial<br>○ No ○ N/A | p9–11 |
| 5.5 | Failure analysis and error metrics | ○ Yes ◉ Partial<br>○ No ○ N/A | p9–11 |

| No | Item ⓘ | Reported ⓘ | Location (if Yes/Partial) |
|---|---|---|---|
| 5.6 | Output stochasticity and reproducibility constraints | ○ Yes ◉ Partial ○ No ○ N/A | p13 |
| 5.7 | Performance effects of different prompt strategies and revisions | ○ Yes ◉ Partial ○ No ○ N/A | p6–7 |
| 5.8 | Model version comparisons and temporal performance variation | ○ Yes ○ Partial ○ No ◉ N/A | Page/Secti |
| 5.9 | Methods for explainability and interpretability of model outputs | ○ Yes ○ Partial ○ No ◉ N/A | Page/Secti |
| 5.10 | Comparison with clinically relevant benchmarks | ○ Yes ◉ Partial ○ No ○ N/A | p2, 9, 13 |
| **6. Implementation** | | | |
| 6.1 | Declared intended application and scope of use | ◉ Yes ○ Partial ○ No ○ N/A | p2, 13–14 |
| 6.2 | Clinical workflow integration | ◉ Yes ○ Partial ○ No ○ N/A | p2, 12 |
| 6.3 | Measured clinical utility or added value | ○ Yes ○ Partial ○ No ◉ N/A | Page/Secti |
| 6.4 | Model limitations, explicit clinical non-use cases, and potential misuse considerations | ◉ Yes ○ Partial ○ No ○ N/A | p1, 13–14 |
| 6.5 | Safety testing and monitoring protocols | ◉ Yes ○ Partial ○ No ○ N/A | p5–6, 8 |
| 6.6 | Data security and privacy safeguards | ○ Yes ◉ Partial ○ No ○ N/A | p6–7, 27 |
| 6.7 | Governance, auditability, and oversight | ○ Yes ◉ Partial ○ No ○ N/A | p5, 13, 15 |

# Summary of Checklist Completion by Section

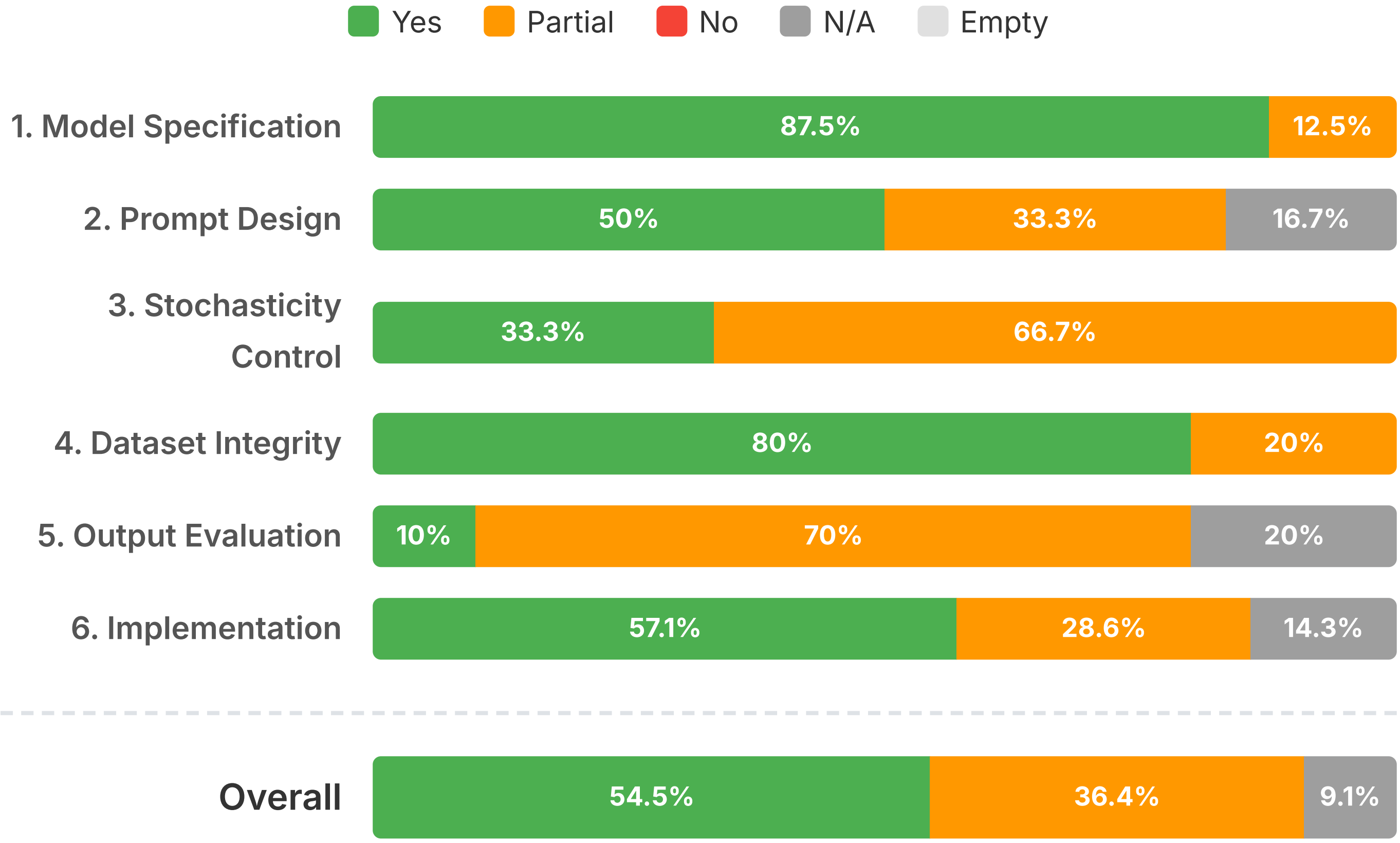

*Percentages are calculated independently and may not sum to exactly 100% due to rounding.

**Note:** Please cite the following article when using this checklist: *Mese I, Akinci D'Antonoli T, Bluethgen C, Bressem K, Cuocolo R, Chaudhari A, Tejani AS, Isaac A, Ponsiglione A, Meddeb A, Khosravi B, Le Guellec B, Kahn CE Jr, Suh CH, Pinto Dos Santos D, Koh DM, Tzanis E, Kotter E, Colak E, Kitamura F, Busch F, Nensa F, Yang G, Müller H, Kather JN, Nawabi J, Kleesiek J, Zhong J, Santinha J, Haubold J, de Almeida JG, Lekadir K, Marias K, Reiner LN, Maier-Hein L, Moy L, Adams LC, Martí-Bonmatí L, Paschali M, Moassefi M, Dietzel M, Huisman M, Ingrisch M, Klontzas ME, Papanikolaou N, Diaz O, Kuriki P, Seeböck P, Rouzrokh P, Strotzer QD, Park SH, Faghani S, Tayebi Arasteh S, Kim SH, Venugopal VK, Kim W, Kocak B. Reporting checklist for foundation and large language models in medical research (REFINE): an international consensus guideline. Diagn Interv Radiol. 2026 Feb 26. doi: 10.4274/dir.2026.263812. Epub ahead of print. PMID: 41742713.*